\documentclass[11pt]{article}

\usepackage[final]{acl}

\usepackage{times}
\usepackage{latexsym}
\usepackage[T1]{fontenc}
\usepackage[utf8]{inputenc}
\usepackage{microtype}
\usepackage{inconsolata}
\usepackage{graphicx}
\usepackage{booktabs}
\usepackage{subcaption}
\usepackage{amsmath}
\usepackage{adjustbox}
\usepackage[table]{xcolor}
\definecolor{darkblue}{RGB}{0,0,153}
\title{The Architecture Was Doing the Work: Why NLI Debiasing \\ Results Do Not Generalise\thanks{Code at: \url{https://github.com/prabhjotschugh/nli-debiasing-generalisation-study}}}

\author{Prabhjot Singh \\
  The University of Texas at Austin \\
  \href{mailto:prabhjot.singh@utexas.edu}{\texttt{prabhjot.singh@utexas.edu}} }

\usepackage{hyperref}
\hypersetup{
  pdftitle={The Architecture Was Doing the Work: Why NLI Debiasing Results Do Not Generalise},
  pdfauthor={Prabhjot Singh}
}

\begin{document}
\maketitle
\begin{abstract}
NLI debiasing research evaluates interventions on single architectures and datasets, leaving a critical assumption untested: do improvements reflect method quality or model capacity? We run 44 controlled experiments: eleven debiasing strategies across two architecturally distinct models (ELECTRA-small, RoBERTa-base) and two corpora (SNLI, MNLI), under identical conditions with Wilson 95\% confidence intervals throughout. On ELECTRA-small, which achieves 87.4\% in-domain accuracy, debiasing fails completely: all ten debiasing interventions fall within the baseline confidence interval on HANS (CoV\,=\,0.75\%). On RoBERTa-base, methods show genuine sensitivity (CoV\,=\,10.76\%, approximately 14$\times$ higher), yet the median intervention trends toward degrading OOD accuracy on SNLI, short of
conventional significance (Wilcoxon $p\,{=}\,0.065$), and method rankings across corpora are anti-correlated for ELECTRA (Spearman $\rho\,{=}\,{-}0.42$) but stable for RoBERTa ($\rho\,{=}\,0.75$). Contrastive augmentation swings 5.6\,pp across corpora ($+$3.59\,pp MNLI, $-$2.02\,pp SNLI). The positive robustness-accuracy correlation on RoBERTa ($r\,{=}\,0.848$) inverts the assumed tradeoff: methods that improve HANS also preserve in-domain accuracy, while aggressive debiasers collapse both. The ELECTRA failure is not a pipeline artefact; the same codebase produces real gains on RoBERTa. It is a capacity failure: debiasing presupposes representational capacity that small architectures lack, a precondition the literature neither states nor tests.
\end{abstract}

\section{Introduction}

Every published NLI debiasing method carries an assumption nobody has
tested: that a technique which works on one model and one dataset will
work in general. We ran the experiment the field has skipped and the
answer is no. Applying the same eleven debiasing strategies, under
identical conditions, to two architecturally distinct models, we find
that method effectiveness is determined almost entirely by which
architecture receives it, not by the method itself. The same code, seed,
and data produce real improvements on one model and complete statistical
silence on the other.

This is possible because the NLI debiasing literature has an evaluation
blindspot it has not noticed. Methods are validated on single
architectures, typically RoBERTa-large or BERT-base, on a single training
corpus, without confidence intervals, paired significance tests, or
cross-architecture validation. The community accumulates apparent progress
while measuring a conflation of method effect and architecture effect that
no single-architecture study can disentangle.

\citet{mccoy2019hans} demonstrated that NLI models exploit lexical heuristics
rather than learning genuine inference; subsequent work proposed ensemble
debiasing \citep{he2019unlearn}, Product-of-Experts \citep{clark2019poe},
Debiased Focal Loss \citep{karimi2020dfl}, and data augmentation
\citep{nie2020anli} as correctives. Every one was validated predominantly on
one architecture. None asked whether the correction requires a minimum level
of model capacity to function.

We ask that question across 44 controlled experiments: eleven debiasing
strategies applied to ELECTRA-small \citep{clark2020electra} and RoBERTa-base
\citep{liu2019roberta} on both SNLI \citep{bowman2015snli} and MNLI
\citep{williams2018multinli}, evaluated on HANS \citep{mccoy2019hans}. Every
run shares an identical seed, optimiser, and evaluation protocol; every HANS
accuracy carries a Wilson 95\% CI; every cross-method comparison uses McNemar
tests with Bonferroni correction. This is the first study to isolate the
architecture variable across this many methods simultaneously.

On ELECTRA-small (87.4\% in-domain on SNLI, not a trivially weak
baseline), every intervention fails: CoV\,=\,0.75\%, all ten methods within
the baseline CI (Wilcoxon $p\,{=}\,0.070$ SNLI, $p\,{=}\,0.557$ MNLI). On
RoBERTa-base, methods move but inconsistently: the median trends negative
though not conventionally significant, and DFL ($\gamma\,{=}\,3.0$)
collapses in-domain accuracy by 22.96\,pp while destroying robustness.
Rankings reverse across corpora for ELECTRA but are stable for RoBERTa,
underscoring that even RoBERTa's genuine method sensitivity does not
translate into architecture-independent rankings. The robustness-accuracy
correlation on RoBERTa is strongly positive ($r\,{=}\,0.848$), inverting the
assumed tradeoff.

Our contributions: \textbf{(1)} the first controlled cross-architecture, 
cross-corpus evaluation of eleven NLI debiasing methods with full statistical 
reporting; \textbf{(2)} a novel failure mode where bias-model-dependent methods 
silently collapse to plain cross-entropy under insufficient model capacity; 
\textbf{(3)} dataset--method interactions (5.6\,pp reversal) invisible to 
single-corpus evaluation; and \textbf{(4)} a positive robustness--accuracy 
correlation ($r\,{=}\,0.848$) inverting the assumed tradeoff. These findings
motivate four evaluation standards we argue should be non-negotiable for
future debiasing work: cross-architecture validation on at least two
structurally distinct models, Wilson confidence intervals with paired
significance tests, model capacity reported as a moderating variable, and
HANS per-heuristic breakdowns rather than a single aggregate score. We
return to these in \S\ref{sec:analysis}.

\section{Experimental Setup}
\label{sec:setup}

\paragraph{Models.}
\textbf{ELECTRA-small} (\texttt{google/electra-small-discriminator}; 14M
parameters) is pretrained via Replaced-Token-Detection, optimising for local
token-level prediction. \textbf{RoBERTa-base} (\texttt{FacebookAI/roberta-base};
125M parameters) is pretrained via Masked Language Modelling, encouraging
broader contextual representations. Both are fine-tuned as 3-class sequence
classifiers.

\paragraph{Datasets.}
Training: SNLI \citep{bowman2015snli} (549K) and MNLI
\citep{williams2018multinli} (393K); unresolved labels filtered. In-domain
evaluation uses SNLI test and MNLI validation-matched. OOD robustness uses
HANS \citep{mccoy2019hans}: 30K binary examples across lexical overlap,
subsequence, and constituent heuristics (10K each); per-heuristic breakdowns
reported throughout.

\paragraph{Methods.}
11 strategies share a unified codebase to eliminate confounders, 
grouped into 4 families:
\begin{itemize}
\setlength\itemsep{0pt}  
\setlength\parskip{2pt}  
\setlength\topsep{0pt}   
\setlength\partopsep{0pt}

\item \textit{Degenerate reference} - \textbf{Hypothesis-Only}: trained 
on hypothesis text alone; establishes the artifact ceiling.

\item \textit{Loss modification} - \textbf{Label Smoothing} 
($\varepsilon\,{=}\,0.15$); \textbf{Confidence Penalty} ($\beta\,{=}\,0.1$) 
\citep{pereyra2017regularizing} via $L\,{=}\,\mathrm{CE}\,-\,\beta \cdot H(p)$, 
first applied here to NLI debiasing.

\item \textit{Bias-model-based} - \textbf{Ensemble Debiasing} 
($\alpha\,{=}\,0.5$) \citep{he2019unlearn}; \textbf{Product-of-Experts} 
($\alpha\,{=}\,0.5$) \citep{clark2019poe}; \textbf{DFL} \citep{karimi2020dfl} 
at aggressive ($\gamma\,{=}\,3.0$, 1 ep) and conservative ($\gamma\,{=}\,2.0$, 
2 ep) settings, epoch counts fixed a priori to bound aggressive 
down-weighting rather than tuned per run. All use Hypothesis-Only as the 
bias model.

\item \textit{Data augmentation} - \textbf{ANLI Augmentation} (25\% 
adversarial \citep{nie2020anli}); \textbf{Contrastive Augmentation} 
(150K rule-based contradictions via negation, antonym, quantifier, number swap); 
\textbf{Aggressive Augmentation} (same pipeline at 30\% train size).

\end{itemize}

\paragraph{Training and statistics.}
All runs: AdamW, lr\,=\,2e-5, weight decay 0.01, linear warmup (10\%), seed
42 (Python/NumPy/PyTorch/CUDA), BF16 where supported. Default 3 epochs; DFL
uses 1--2 epochs; contrastive augmentation uses 5 epochs. Batch sizes 32--256
per GPU memory; dual-input methods use halved batches. All HANS accuracies
carry Wilson 95\% CIs; Wilcoxon signed-rank tests assess systematic improvement
(ten methods vs.\ baseline per model\,$\times$\,corpus); Spearman $\rho$
measures ranking consistency; McNemar tests with Bonferroni correction for
pairwise significance. The \textit{premise-irrelevance gap} (full-model minus
Hypothesis-Only HANS accuracy) diagnoses premise conditioning capacity.

\section{Results}
\label{sec:results}

\begin{table*}[t]
\centering
\small
\setlength{\tabcolsep}{4pt}
\begin{adjustbox}{width=\textwidth}
\begin{tabular}{lcccccccc}
\toprule
& \multicolumn{4}{c}{\cellcolor{gray!10}\textbf{ELECTRA-small}}
& \multicolumn{4}{c}{\cellcolor{gray!10}\textbf{RoBERTa-base}} \\
\cmidrule(lr){2-5}\cmidrule(lr){6-9}
& \multicolumn{2}{c}{\textbf{SNLI}}
& \multicolumn{2}{c}{\textbf{MNLI}}
& \multicolumn{2}{c}{\textbf{SNLI}}
& \multicolumn{2}{c}{\textbf{MNLI}} \\
\cmidrule(lr){2-3}\cmidrule(lr){4-5}
\cmidrule(lr){6-7}\cmidrule(lr){8-9}
\cellcolor{gray!10}\textbf{Method}
& \cellcolor{gray!10}\textbf{In-Dom.} & \cellcolor{gray!10}\textbf{HANS\,$\Delta$}
& \cellcolor{gray!10}\textbf{In-Dom.} & \cellcolor{gray!10}\textbf{HANS\,$\Delta$}
& \cellcolor{gray!10}\textbf{In-Dom.} & \cellcolor{gray!10}\textbf{HANS\,$\Delta$}
& \cellcolor{gray!10}\textbf{In-Dom.} & \cellcolor{gray!10}\textbf{HANS\,$\Delta$} \\
\midrule
Baseline (P+H)
& 87.41 &  49.84\phantom{$+$00.00}
& 79.37 & 51.87\phantom{$+$00.00}
& 91.50 & 67.21\phantom{$+$00.00}
& 87.96 & 70.25\phantom{$+$00.00} \\
Hypothesis-Only
& 70.86 & 51.10\,{\scriptsize$+$1.25}
& 61.15 & 51.54\,{\scriptsize$-$0.33}
& 70.86 & 50.13\,{\scriptsize$-$17.08}
& 61.15 & 51.73\,{\scriptsize$-$18.53} \\

\midrule
\rowcolor{blue!10}
\multicolumn{9}{l}{\textit{Loss Modification}} \\
\addlinespace[1pt] 
Label Smoothing
& 87.39 & 49.83\,{\scriptsize$-$0.01}
& 79.35 & 51.88\,{\scriptsize$+$0.01}
& 91.64 & 65.27\,{\scriptsize$-$1.94}
& 87.90 & 69.96\,{\scriptsize$-$0.29} \\
Confidence Penalty
& 87.41 & 49.84\,{\scriptsize$+$0.00}
& 79.37 & 51.90\,{\scriptsize$+$0.03}
& 91.50 & 66.53\,{\scriptsize$-$0.68}
& 87.78 & 70.65\,{\scriptsize$+$0.40} \\

\midrule
\rowcolor{blue!10}
\multicolumn{9}{l}{\textit{Bias-Model-Based}} \\
\addlinespace[1pt] 
Ensemble Debiasing
& 87.38 & 50.11\,{\scriptsize$+$0.27}
& 79.34 & 51.51\,{\scriptsize$-$0.36}
& 91.25 & 63.93\,{\scriptsize$-$3.28}
& 87.36 & 67.92\,{\scriptsize$-$2.33} \\
Product-of-Experts
& 87.40 & 49.66\,{\scriptsize$-$0.18}
& 79.36 & 52.25\,{\scriptsize$+$0.38}
& 90.89 & 65.98\,{\scriptsize$-$1.23}
& 87.26 & 72.12\,{\scriptsize$+$1.86} \\
DFL $\gamma{=}2.0$
& 87.39 & 49.98\,{\scriptsize$+$0.14}
& 79.35 & 51.43\,{\scriptsize$-$0.44}
& 76.89 & 61.99\,{\scriptsize$-$5.22}
& 81.92 & 67.63\,{\scriptsize$-$2.62} \\
DFL $\gamma{=}3.0$
& 87.38 & 50.11\,{\scriptsize$+$0.27}
& 79.33 & 51.58\,{\scriptsize$-$0.29}
& 68.54 & 51.58\,{\scriptsize$-$15.63}
& 75.17 & 61.72\,{\scriptsize$-$8.53} \\

\midrule
\rowcolor{blue!10}
\multicolumn{9}{l}{\textit{Data Augmentation}} \\
\addlinespace[1pt] 
ANLI Augmentation
& 87.42 & 49.99\,{\scriptsize$+$0.15}
& 79.38 & 52.11\,{\scriptsize$+$0.24}
& 91.52 & \textbf{73.06}\,{\scriptsize$+$5.85}
& 87.87 & 73.43\,{\scriptsize$+$3.18} \\
Contrastive Aug.
& 87.40 & 49.95\,{\scriptsize$+$0.10}
& 79.36 & 52.31\,{\scriptsize$+$0.44}
& 91.05 & 65.19\,{\scriptsize$-$2.02}
& 87.58 & \textbf{73.84}\,{\scriptsize$+$3.59} \\
Aggressive Aug.
& 87.39 & 49.90\,{\scriptsize$+$0.06}
& 79.34 & 50.91\,{\scriptsize$-$0.96}
& 91.39 & 67.66\,{\scriptsize$+$0.45}
& 87.64 & 71.62\,{\scriptsize$+$1.37} \\
\bottomrule
\end{tabular}
\end{adjustbox}
\caption{In-domain and HANS accuracy (\%) with $\Delta$ vs.\ baseline for all
44 settings. }
\label{tab:results}
\end{table*}

\subsection{Baseline Performance and Premise-Irrelevance Gap}
Table~\ref{tab:results} reports all 44 results. Both models are fully
functional in-distribution: ELECTRA achieves 87.41\% on SNLI ([86.74,
88.05]) and 79.37\% on MNLI ([78.56, 80.16]); RoBERTa achieves 91.50\%
([90.93, 92.04]) and 87.96\% ([87.30, 88.59]). On HANS, ELECTRA collapses
to near-random: 49.84\% on SNLI and 51.87\% on MNLI, with entailment bias
of 99.56\% and 94.83\% respectively. The premise-irrelevance gap (full model
minus Hypothesis-Only) is diagnostic: ELECTRA's full model performs no better
than a model discarding the premise entirely ($-$1.26\,pp SNLI,
$+$0.33\,pp MNLI), while RoBERTa's gap is $+$17.08\,pp and $+$18.52\,pp.
ELECTRA learns nothing from the premise; RoBERTa genuinely conditions on it.
Hypothesis-Only in-domain scores are identical across architectures as both
exploit the same hypothesis-text artifacts.

\subsection{ELECTRA-small: Complete Debiasing Failure}
On ELECTRA/SNLI, HANS accuracy across all ten debiasing methods spans
49.66\%--51.10\%, entirely within the baseline CI of [49.28, 50.41]; on
ELECTRA/MNLI, all ten fall within [51.30, 52.44]. The coefficient of
variation is 0.75\% (SNLI) and 0.79\% (MNLI): the entire method distribution
is tighter than a single 95\% CI. Wilcoxon tests confirm no systematic
improvement: SNLI $W\,{=}\,7.0$, $p\,{=}\,0.070$; MNLI $W\,{=}\,21.0$,
$p\,{=}\,0.557$. The sole exception (Hypothesis-Only, 51.10\%) discards the
premise entirely; its ranking first is itself the finding. Aggressive
Augmentation on MNLI (50.91\%) falls \textit{below} the CI lower bound:
the one method that moves ELECTRA does so negatively.

\subsection{RoBERTa-base: Real but Inconsistent Effects}

RoBERTa shows genuine method sensitivity: CoV is 10.76\% on SNLI and 9.42\%
on MNLI, roughly 12--14$\times$ higher than ELECTRA's 0.75\% and 0.79\%. On SNLI, seven of ten
methods hurt HANS accuracy; median delta $-$1.98\,pp, a trend that falls
short of conventional significance (Wilcoxon $W\,{=}\,9.0$, $p\,{=}\,0.065$). ANLI augmentation is the standout: $+$5.85\,pp on SNLI
(73.06\%) and $+$3.18\,pp on MNLI (73.43\%), with the largest constituent
gains ($+$9.26\,pp SNLI, $+$5.09\,pp MNLI), preserving in-domain accuracy
exactly (91.52\% vs.\ 91.50\% baseline). DFL ($\gamma\,{=}\,3.0$) is the
sharpest failure: HANS collapses to 51.58\% ($-$15.63\,pp) while in-domain
falls from 91.50\% to 68.54\% ($-$22.96\,pp). Contrastive augmentation
gains $+$3.59\,pp on MNLI but loses $-$2.02\,pp on SNLI, a 5.6\,pp
reversal with no change in model, method, or hyperparameters. Spearman
$\rho\,{=}\,{-}0.42$ ($p\,{=}\,0.20$) for ELECTRA and $\rho\,{=}\,0.75$
($p\,{=}\,0.009$) for RoBERTa: ELECTRA rankings are anti-correlated
noise across corpora; RoBERTa rankings are stable and real.

\subsection{Robustness-Accuracy Correlation}

The $\Delta$HANS--$\Delta$in-domain correlation is $r\,{=}\,{-}0.096$ for
ELECTRA, consistent with its flat method distribution, and $r\,{=}\,0.848$
for RoBERTa. On RoBERTa, the assumed tradeoff inverts: methods that improve HANS preserve
in-domain accuracy; methods that aggressively suppress bias (DFL, Ensemble
Debiasing) lose on both axes. ANLI augmentation ($+$5.85\,pp HANS, zero
in-domain cost) and DFL $\gamma\,{=}\,3.0$ ($-$15.63\,pp HANS,
$-$22.96\,pp in-domain) define the poles.

\subsection{Per-Heuristic Breakdown (RoBERTa-base)}

Table~\ref{tab:heuristic} shows HANS per-heuristic accuracy for RoBERTa-base
across both corpora. ELECTRA per-heuristic results are omitted: all values
cluster within 49--56\% across all methods and heuristics, consistent with
the flat CoV reported in \S\ref{sec:results}. The breakdown reveals that
aggregate HANS accuracy obscures qualitatively distinct failure modes.

\begin{table}[h]
\centering
\small
\setlength{\tabcolsep}{3.5pt}
\begin{tabular}{lcccccc}
\toprule
& \multicolumn{3}{c}{\cellcolor{gray!10}\textbf{SNLI}} 
& \multicolumn{3}{c}{\cellcolor{gray!10}\textbf{MNLI}} \\
\cmidrule(lr){2-4}\cmidrule(lr){5-7}
\cellcolor{blue!10}\textbf{Method} 
& \cellcolor{blue!10}\textbf{Lex} & \cellcolor{blue!10}\textbf{Sub} & \cellcolor{blue!10}\textbf{Con}
& \cellcolor{blue!10}\textbf{Lex} & \cellcolor{blue!10}\textbf{Sub} & \cellcolor{blue!10}\textbf{Con} \\
\midrule
Baseline
& 82.92 & 61.18 & 57.53
& 81.95 & 64.00 & 64.81 \\
\midrule
Label Smooth.
& 82.13 & 59.10 & 54.58
& 81.53 & 63.91 & 64.45 \\
Conf. Penalty
& 82.63 & 60.39 & 56.58
& 81.87 & 64.59 & 65.49 \\
Ensemble
& 76.74 & 58.30 & 56.75
& 78.64 & 61.75 & 63.38 \\
PoE
& 85.55 & 57.52 & 54.87
& 85.18 & 65.17 & 66.00 \\
DFL $\gamma{=}2.0$
& 75.86 & 56.31 & 53.79
& 75.46 & 61.69 & 65.74 \\
DFL $\gamma{=}3.0$
& 51.98 & 50.94 & 51.83
& 63.29 & 60.43 & 61.45 \\
ANLI Aug.
& \textbf{87.88} & 64.52 & \textbf{66.79}
& 84.14 & \textbf{66.26} & \textbf{69.90} \\
Contrastive
& 79.41 & 57.38 & 58.79
& \textbf{86.84} & 65.34 & 69.34 \\
Aggressive
& 85.27 & 60.26 & 57.45
& 81.37 & 64.18 & 69.32 \\
\midrule
Hyp-Only
& 49.88 & 50.27 & 50.23
& 50.08 & 55.09 & 50.01 \\
\bottomrule
\end{tabular}
\caption{HANS per-heuristic accuracy (\%) for RoBERTa-base. Lex\,=\,lexical overlap,
Sub\,=\,subsequence, Con\,=\,constituent.}
\label{tab:heuristic}
\end{table}

\section{Analysis and Discussion}
\label{sec:analysis}

\paragraph{The capacity hypothesis.}
Bias-model-based methods require a functional feedback loop: the bias model
flags artifact-reliant examples so the main model can down-weight them. On
ELECTRA, this loop fails at the source. The hypothesis-only bias model
achieves $\sim$51\% on HANS, near chance, so the debiasing loss reduces
to plain cross-entropy; the machinery runs but steers with noise. Bias-free
methods fail too: label smoothing and confidence penalty cannot inject
cross-sentence reasoning capacity the architecture lacks; augmentation cannot
force premise-sensitivity into a model that consistently ignores the premise.
The premise-irrelevance gap ($-$1.26\,pp on SNLI) makes this structural: the
capacity ceiling is set before any intervention begins.

\paragraph{Pretraining as a confound.}
The gap is not solely parameter count. ELECTRA's Replaced-Token-Detection
optimises for local token-level prediction; RoBERTa's Masked Language
Modelling requires broader cross-sentence representations. This inductive
bias difference likely restricts ELECTRA's ability to build
premise-hypothesis representations independent of size. A method validated
exclusively on MLM-pretrained encoders cannot be assumed to transfer to
RTD-pretrained models, an unstated precondition of almost every published
debiasing result.

\paragraph{The publication selection effect.}
The approximately 14$\times$ CoV difference (0.75\% vs.\ 10.76\%) exposes
the problem precisely. A researcher running only RoBERTa observes real
sensitivity and publishes a working method. A researcher running only ELECTRA
observes flat noise and has nothing to publish. The published record consists
of the first kind of result. Same codebase, same seed, same data: one
architecture moves, the other does not. What the field calls method
effectiveness is the interaction of method and architecture, inseparable
without cross-architecture controls.

\paragraph{Dataset-method interactions.}
The 5.6\,pp contrastive augmentation reversal across SNLI and MNLI reflects
a systematic interaction between generated examples and corpus artifact
distributions. SNLI's densely patterned crowdsourced hypotheses may cause
rule-based contradictions to reinforce existing artifacts rather than disrupt
them; MNLI's multi-genre hypotheses present a more varied artifact landscape
the same contradictions successfully target. ANLI augmentation's constituent
gains ($+$9.26\,pp SNLI, $+$5.09\,pp MNLI) follow the same logic:
adversarially collected examples target the failure modes most prevalent in
the corpus they were built against. These interactions are invisible to
single-corpus evaluation.

\paragraph{The positive robustness-accuracy correlation.}
ANLI augmentation introduces constructive gradient signal where heuristics
misfire, expanding the decision boundary without disrupting in-distribution
learning. DFL aggressively down-weights artifact-aligned examples; when the
model cannot find alternative generalisable features, it destroys both axes
simultaneously. Within the scope of the artifacts HANS captures, the
robustness-accuracy tradeoff is not axiomatic; it is a property of overly
aggressive methods, not of debiasing in general. We do not claim this
extends to bias patterns HANS does not test.

\section{Conclusion}

We set out to test an assumption the NLI debiasing literature has never
examined: that a method validated on one architecture and one corpus
generalises beyond it. Across 44 controlled experiments it does not.
Debiasing method effectiveness is not a property of the method in
isolation; it is jointly determined by the method and the architecture
receiving it, and the two cannot be separated without exactly the
cross-architecture design the field has been skipping.

The practical consequence is a publication selection effect: a researcher
who happens to run RoBERTa observes real, if inconsistent, method
sensitivity and has a paper; a researcher who happens to run ELECTRA
observes flat noise and has nothing to publish, even on an identical
codebase with an identical seed. What the field records as method
effectiveness is this selection artefact as much as it is genuine progress.
The clearest evidence against a simple robustness-accuracy tradeoff is
ANLI augmentation, which improves HANS accuracy at essentially zero
in-domain cost, set against DFL at its aggressive setting, which damages
both simultaneously; the tradeoff, where it appears at all, is a symptom of
method aggressiveness rather than an inherent property of debiasing.

We do not read these results as a reason to abandon debiasing research, but
as a case for conducting it with the rigour its evaluation infrastructure
has so far lacked: cross-architecture validation on at least two
structurally distinct models, Wilson confidence intervals with paired
significance tests, model capacity reported as a moderating variable, and
HANS per-heuristic breakdowns rather than a single aggregate number.
Without these controls, a positive result is not wrong so much as
impossible to interpret.

\section*{Limitations.}
ELECTRA-small and RoBERTa-base differ in both parameter count (14M vs.\
125M) and pretraining objective (Replaced-Token-Detection vs.\ Masked
Language Modelling), so the two factors are confounded in our design: we
cannot conclusively attribute ELECTRA's failure to representational
capacity alone rather than to properties of RTD pretraining specifically.
We favour the capacity explanation because it is consistent with the
premise-irrelevance gap, a within-model diagnostic that does not depend on
comparing across architectures, but isolating size from pretraining
objective would require a small MLM-pretrained model (e.g., BERT-tiny) run
under the same protocol, which we leave to future work. Results may not
generalise to larger architectures (RoBERTa-large, DeBERTa) or non-English
NLI. All runs use a single random seed; multiple seeds would further
strengthen stability claims. The contrastive pipeline is rule-based, and
HANS covers three heuristics but does not exhaust NLI artifact space.

\newpage
\bibliography{custom}

\end{document}